\documentclass[letterpaper, 10 pt, conference]{ieeeconf}

\IEEEoverridecommandlockouts

 \usepackage{amsmath}
 \usepackage{amssymb}
 \usepackage[dvipsnames,table]{xcolor}
 \usepackage{graphicx}
 \usepackage{float}
 \usepackage{booktabs}
\usepackage{array}
\usepackage{tabularx}
 \usepackage{algorithm}
 \usepackage{algpseudocode}
 \usepackage{cite}
 \usepackage{xurl}
 \usepackage{tikz}
 \usepackage{cuted}
 \usepackage{capt-of}
 \usepackage{xcolor}

 \usepackage[font=footnotesize]{caption}
 \newcommand{\website}{\url{https://adaptive-vla-reasoning.github.io}}

 \usepackage[bookmarks=True]{hyperref}

\hypersetup{
	colorlinks=true,
	linkcolor=orange,
	filecolor=magenta,      
	urlcolor=magenta,
	citecolor=orange,
}

 \usetikzlibrary{positioning, arrows.meta, fit}
\newcommand{\dn}{\textcolor{ForestGreen}{\ensuremath{\blacktriangledown}}}
\newcommand{\nc}{\textcolor{black!35}{\ensuremath{\bullet}}}
 \newcommand{\methodname}{\textsc{AWARE}}
 \AtBeginDocument{\bstctlcite{IEEEauthorcontrol}}

\newcommand{\nt}[1]{#1}
\makeatletter\newcommand{\settablecaptype}{\def\@captype{table}}\makeatother

\def \papermode{draft}  %

\def \draftmode{draft}

\ifx \papermode \draftmode
    \newcommand{\todo}[1]{{\color{TODORed}#1}}
    \newcommand{\TODO}[1]{\textbf{\color{TODORed}[TODO]: #1}}
    
    \newcommand{\tldr}[1]{\medskip \noindent {\color{TLDRViolet}{[TL;DR] :: #1}}}
    
    \newcommand{\needcite}{{\color{MissingCyan}[NEED CITE]}}

    \newcommand{\makecomment}[3]{\noindent {\color{#2}[\textbf{#1}]: #3}}

\else
    \newcommand[\todo][1]{}
    \newcommand[\TODO][1]{}
    \newcommand{\tldr}[1]{}

    \newcommand{\needcite}[1]{}
    \newcommand{\warning}[1]{}
    \newcommand{\maybe}[1]{}
    \newcommand{\makecomment}[3]{}
\fi
\definecolor{cBlue}{RGB}{0, 114, 188}

\title{\LARGE \bf
Think Less, Act Better: Adaptive Reasoning for Vision-Language-Action Models}

\author{\v{S}imon Sukup$^{1,2}$, Albert Wilcox$^{1,2,3}$, Giuliano Albanese$^{4}$, Carl Brander$^{2}$, Isar Meijer$^{2}$,
Reuben Tan$^{2}$,\\ Marc Pollefeys$^{1,2}$, Oier Mees$^{1,2}$
\\
\website
\thanks{$^{1}$ETH Z\"urich, $^{2}$Microsoft, $^{3}$Georgia Institute of Technology, $^{4}$INSAIT. Correspondence: \href{mailto:ssukup@ethz.ch}{\texttt{ssukup@ethz.ch}}.}%
}

\begin{document}
\makeatletter
\let\@oldmaketitle\@maketitle
\renewcommand{\@maketitle}{%
  \@oldmaketitle

  {\centering
    \includegraphics[
      trim={0cm 3.2cm 0cm 2cm},
      clip,
      width=\textwidth
    ]{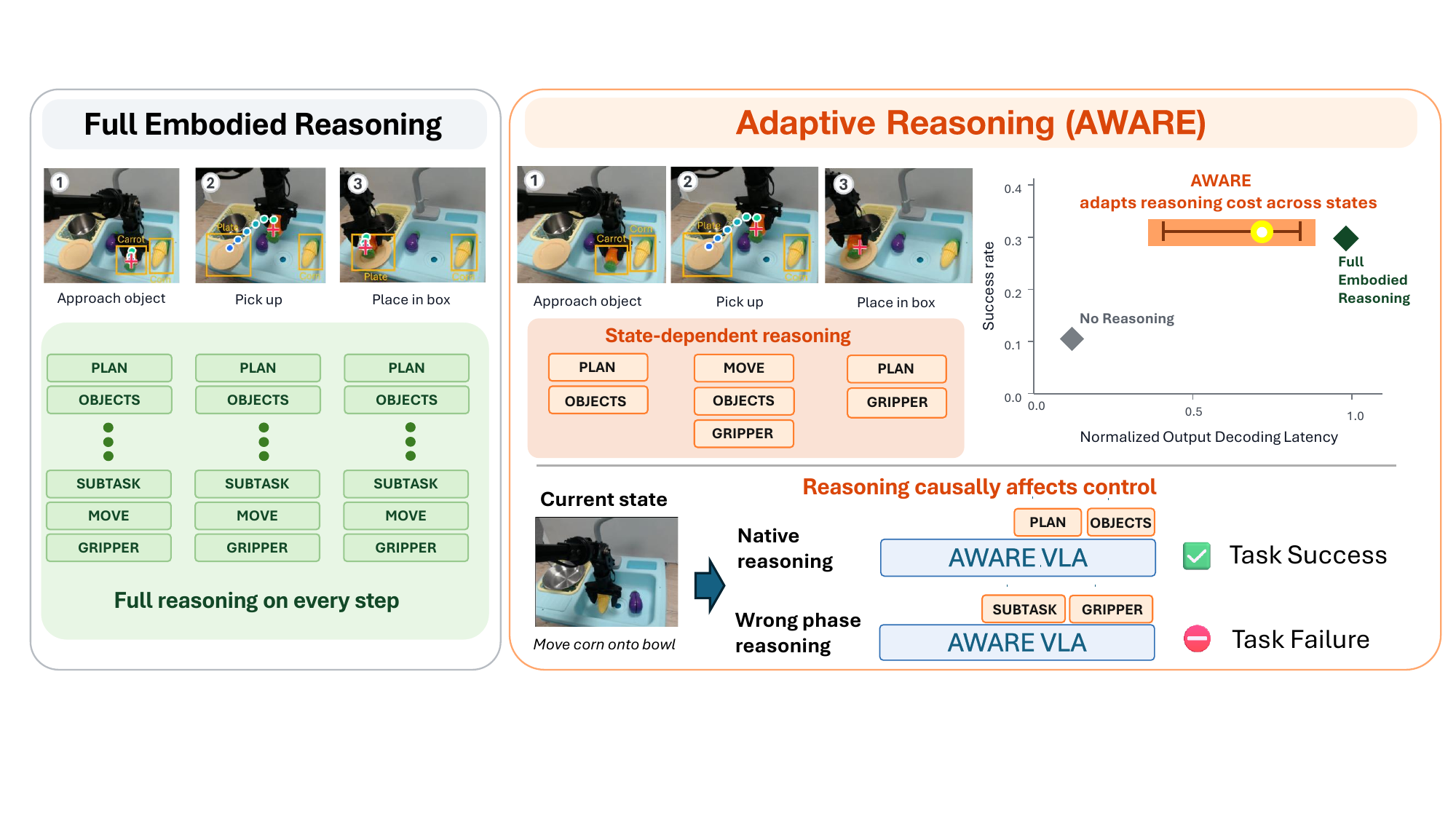}\par
  }
  \vspace{0.25em}

  \refstepcounter{figure}%
  \label{fig:teaser}%
  {\footnotesize
    \noindent
    \textbf{Fig. \thefigure:}
    \textbf{Adaptive embodied reasoning.}
    Unlike full embodied chain-of-thought reasoning, which generates the complete reasoning trace at every control step, AWARE adapts what and how much it reasons about to the current state. This preserves full-reasoning task performance at lower inference cost, while causal interventions show that changing the reasoning can
    substantially affect control success. The normalized output decoding latency denotes the time necessary to generate the full model output at inference, including reasoning and action tokens, normalized with respect to the Full-Reasoning baseline.
    \par
  }
  \medskip
  \vspace{-10pt}
}
\makeatother

 \bstctlcite{IEEEauthorcontrol}
 
 \maketitle
 \setcounter{figure}{1}
 \thispagestyle{empty}

\pagestyle{empty}

\begin{abstract}
Robot chain-of-thought (CoT) reasoning can improve the performance and generalization of Vision-Language-Action (VLA) policies by generating intermediate reasoning before predicting actions. However, embodied CoT policies typically produce long, structured reasoning traces at every control step, substantially increasing inference latency even when many reasoning primitives are not relevant to the current state. To this end, we propose a novel offline approach for adaptive embodied reasoning that teaches a VLA when to reason, what to reason about and how much reasoning to generate at each control step. Starting from a full-reasoning policy, we use its own action predictions to identify compact, action-predictive reasoning traces and learn them through self-distillation while preserving action behavior.
Extensive experiments across simulated benchmarks and real-world manipulation show that \methodname{} reduces generated reasoning primitives by up to 30\% in simulation and by 40.85\% on a real-world WidowX robot, while maintaining task success comparable to Full-Reasoning. We further find that its reasoning changes systematically across manipulation phases, adapting both how much it reasons and what it reasons about to the current control state. Finally, causal interventions demonstrate that this reasoning directly affects control: using otherwise correct reasoning at the wrong manipulation phase drops task success from 88\% to 46\%.

\end{abstract}

\section{INTRODUCTION}

Humans have the ability to adapt their reasoning to the situation at hand, acting quickly in familiar settings while reasoning more carefully in unfamiliar or difficult ones. 
This distinction between automatic and deliberate modes of thinking has a long history in cognitive science~\cite{schneider1977controlled,rasmussen1983skills,norman1986attention,stanovich200024}, and is commonly described today in terms of System 1 and System 2 reasoning~\cite{kahneman2011thinking,evans2013dual}. Importantly, this is not a binary choice: we can vary both how much we reason and what we reason about depending on the situation.

In contrast, current Vision-Language-Action (VLA) policies do not yet capture this flexibility. Standard VLAs predict actions directly from observations~\cite{brohan2023rt,kim2024openvla,black2024pi_0}, while embodied chain-of-thought (CoT) policies~\cite{zawalski2024ecot,clark2025action,team2025gemini,zhao2025cot} generate grounded intermediate reasoning before acting. Although such reasoning can improve performance and generalization, these policies typically generate a long, structured reasoning trace at every control step. The length of these traces can significantly increase inference latency, rendering the embodied CoT-based policies impractical for closed-loop control.
Furthermore, the reasoning that is useful for one action might not be useful for the next: high-level planning may matter when deciding what to do, spatial reasoning while approaching an object, and gripper reasoning during contact.
This raises a natural question: \emph{can a VLA learn when to reason, what to reason about, and how much reasoning is needed for each action?}

Learning adaptive embodied reasoning requires more than deciding whether to reason: a policy must determine what to reason about and when that reasoning is needed.
Existing approaches reduce reasoning cost by omitting explicit reasoning~\cite{chen2025ecotlite}, reusing it across control steps~\cite{duan2025fastecot} or adapting latent computation~\cite{tur2026recurrentdepth,dao2026direct,allen2026molmoact2}. These methods adapt the amount or frequency of computation, but do not explicitly treat the semantic composition of reasoning as a control-dependent decision. 
We instead study how a VLA can learn state-dependent reasoning \emph{within trajectories}, entirely from offline robot demonstrations. Our key observation is that the relevance of a reasoning primitive can be estimated from its effect on action prediction. By selectively removing reasoning primitives and measuring the resulting action-prediction error, we obtain an action-grounded signal for what reasoning is needed at each control state.

Building on this observation, we introduce \methodname{}  (\textbf{A}ction-a\textbf{W}are
\textbf{A}daptive \textbf{R}easoning for \textbf{E}mbodied control), an offline approach for adaptive embodied reasoning.
Starting from a VLA trained with full embodied reasoning, we evaluate different subsets of reasoning primitives and identify compact traces that best predict the demonstrated action. 
We then distill these state-dependent reasoning traces back into the policy while preserving the control behavior of the full-reasoning model.
At inference time, the resulting VLA decides when to reason, what to reason about, and how much reasoning to generate directly from the current observation, without online reinforcement learning or an external verifier.

Our extensive evaluation across simulated and real-world manipulation
shows that AWARE reduces generated reasoning primitives by up to 30\%
in simulation and by 40.85\% on a real-world WidowX robot, while
preserving Full-Reasoning performance.
We find that the learned reasoning changes systematically across control states and manipulation phases.
More importantly, causal interventions show that these reasoning decisions directly affect control: using otherwise correct reasoning from the wrong manipulation phase reduces task success from 88.0\% to 46.2\%, while perturbing reasoning that is irrelevant to the current action degrades success less than perturbing action-relevant reasoning.
Together, these results show that effective embodied reasoning depends not only on how much a policy reasons, but also on \emph{what} it reasons about and \emph{when}.

\section{RELATED WORK}

\subsection{Embodied Reasoning}
Vision-Language-Action (VLA) models adapt pretrained vision-language models
to robot control by predicting actions from visual observations and language
instructions~\cite{brohan2023rt,kim2024openvla,black2024pi_0}.
Leveraging large-scale vision-language pretraining and diverse robot data,
VLAs have demonstrated strong generalization across tasks, scenes, and robot
embodiments~\cite{intelligence2025pi_,bjorck2025gr00t,team2025gemini}.

Inspired by chain-of-thought (CoT) reasoning in language models~\cite{wei2022chain,kojima2022large}, 
recent robot policies generate
intermediate reasoning before predicting actions.
ECoT~\cite{zawalski2024ecot}, for example, autoregressively generates
grounded reasoning primitives for task planning, spatial grounding, motion,
and robot state.
Subsequent work has explored hierarchical language motions~\cite{belkhale2024rth}, spatial reasoning~\cite{sun2025emmax},
action-centric representations~\cite{zhong2026acot}, and visual or spatial
reasoning~\cite{huang2025thinkact,lee2025molmoact,spear2026,allen2026molmoact2}. While these works primarily study what intermediate reasoning should represent, they typically use a fixed reasoning structure at inference time. We instead study which reasoning is needed at each control state and how it should change throughout a trajectory.

\subsection{Efficient and Adaptive Embodied Reasoning}
Generating an autoregressive reasoning trace before every action can
substantially increase inference cost.
ECoT-Lite~\cite{chen2025ecotlite} develops training strategies that can omit
explicit reasoning at inference, while Fast ECoT~\cite{duan2025fastecot}
exploits temporal redundancy by reusing reasoning across control steps.
Other approaches adapt latent computation or selectively recompute
intermediate representations~\cite{tur2026recurrentdepth,dao2026direct,
allen2026molmoact2}. These approaches primarily address how to execute reasoning more efficiently. We focus on learning what reasoning each action needs:
when to reason, what to reason about and how much reasoning to generate for the current control state.

Learning these decisions requires a signal for which information
matters to control. EyeRobot~\cite{kerr2025eyerobotlearninglook} uses action prediction to learn where a robot should look, while R\&B-EnCoRe~\cite{ganai2026rnb} uses action-predictiveness to refine the content of reasoning supervision. We build on this connection to identify which combinations of reasoning primitives best support
action prediction at each control state.

\subsection{Reasoning Distillation}
Reasoning distillation has been widely studied in language models, where
teacher-generated reasoning traces provide supervision for a student
~\cite{ho2023large,hsieh2023distilling,shridhar2023distilling}.
Beyond distilling complete rationales, prior work has also explored retaining
only their most informative parts~\cite{feng2024keypoint}.
Related ideas have been applied to robot policies by distilling explicit
reasoning into compact latent representations~\cite{huang2026fastthinkact}
or transferring capabilities across VLA models
~\cite{fang2025dualvla,huang2026rtvla}.
In contrast, our work investigates how self-distillation can preserve a VLA's
full-reasoning action behavior while allowing its explicit reasoning to change in content and length across control states.

\section{METHOD}

\begin{figure*}[t]
\centering
\includegraphics[trim={1cm 5.5cm 2cm 0.4cm}, clip, width=\textwidth]{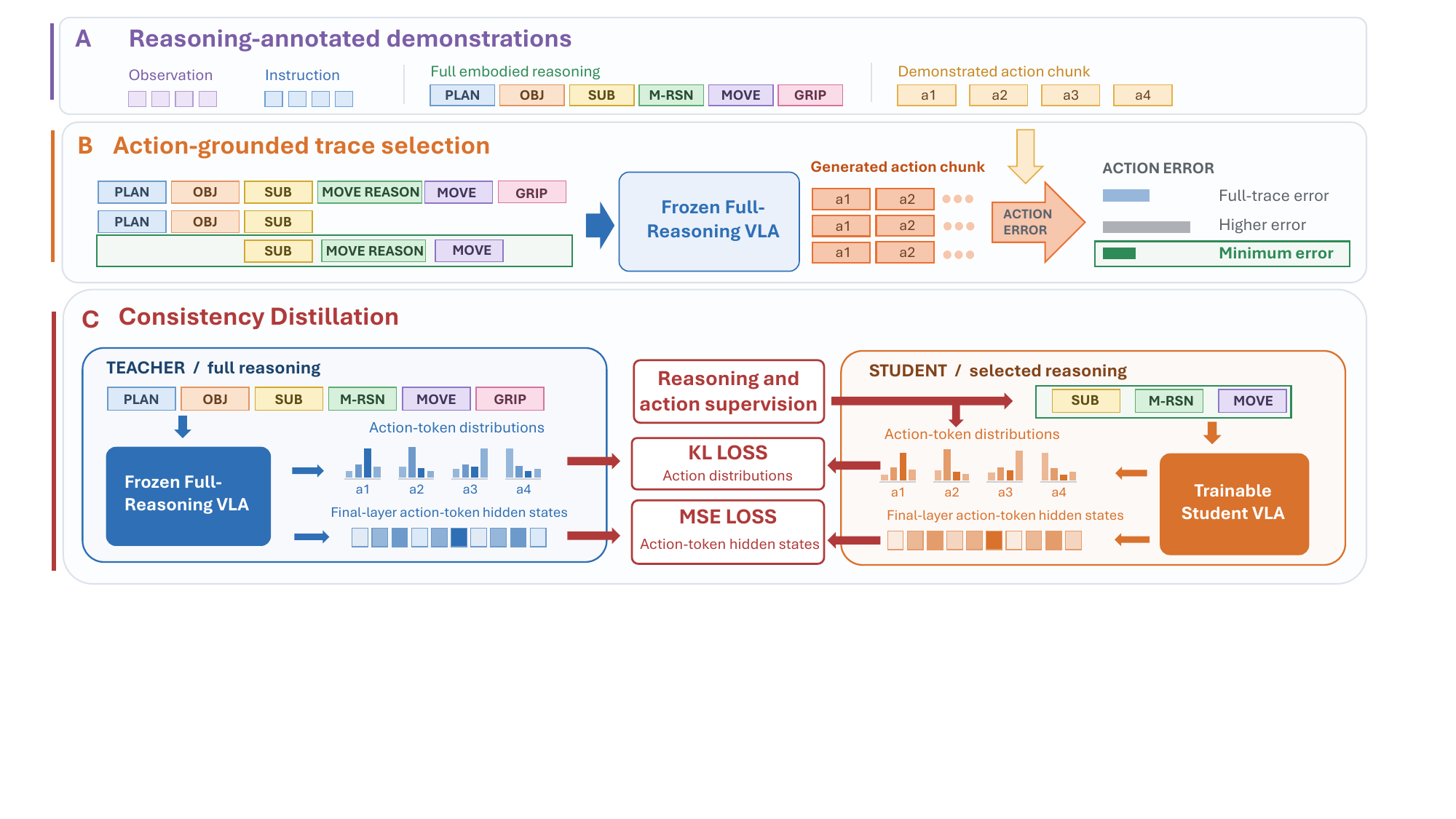}
\caption{Selecting shorter reasoning traces and consistency distillation. (A) Our method is initiated with a reasoning dataset used to post-train an autoregressive VLA to generate intermediate reasoning before action prediction.   
(B) A frozen full-reasoning policy scores candidate masks by action error.
The action-first rule minimizes error and uses trace length only to break exact
ties. (C) The student learns the selected trace and
action while matching the full-trace teacher at action-token logits and hidden
states. }
\label{fig:method_cd}
\end{figure*}
The goal of \methodname{} is to learn a VLA that reasons selectively, generating only the reasoning needed for the current action. Our approach consists of two stages. First, we identify state-dependent reasoning targets by selectively removing reasoning primitives from offline demonstrations and measuring their effect on action prediction. Second, we distill these targets back into the full-reasoning policy while preserving its action behavior. At inference time, \methodname{} decides what and how much to reason about directly from the current observation.

We consider autoregressive reasoning VLAs that generate a structured sequence
of reasoning primitives before predicting the action in the same sequence.
Given an offline robot demonstration dataset
$\mathcal{D}=\{(x_t,a_t^*,y_t^{\mathrm{full}})\}$,
$x_t$ denotes the current observation and language instruction,
$a_t^*$ the demonstrated action, and
$y_t^{\mathrm{full}}=(r_t^1,\ldots,r_t^K)$ the full reasoning trace composed
of $K$ semantic reasoning primitives.
A subset of these primitives defines a candidate reasoning trace
$y_t^m$, where $m\in\{0,1\}^K$ indicates which primitives are retained.

\subsection{Action-Grounded Reasoning Selection}
Our key idea is to use action prediction as a task-grounded signal for
determining which reasoning is relevant in each state. 
For every demonstration sample $(x_t,a_t^*,y_t^{\mathrm{full}})$, we construct
a set of candidate masks $\mathcal{M}_t$ that retain different subsets of the
$K$ reasoning primitives.
Each mask $m\in\mathcal{M}_t$ defines a candidate trace $y_t^m$.

$\mathcal{M}_t$ contains either all $2^K$ subsets of primitives or, when
$K$ is large, a random sample of them; the empty and the full trace are always
included. Each candidate is scored by the frozen full-reasoning policy $\pi_0$.
Conditioned on the candidate reasoning trace, the policy predicts an action
chunk, which we compare to the demonstrated action:
\begin{equation}
    e_t(m) =
    \left\|
    \operatorname{Decode}\!\left(
        \pi_0(a \mid x_t, y_t^m)
    \right)
    - a_t^*
    \right\|_1 .
    \label{eq:action_error}
\end{equation}
Intuitively, if removing a reasoning primitive increases the action-prediction
error, that primitive contains information relevant to the current action.
Conversely, reasoning that can be removed without degrading action prediction
is a natural candidate to omit.

We select the candidate with the lowest action-prediction error. With discrete actions, exact ties are common. We break such ties by trace length:
\begin{equation}
    m_t^*
    =
    \arg\min_{m\in\mathcal{M}_t}
    \left(
        e_t(m),
        n_{\mathrm{tok}}(y_t^m)
    \right),
    \label{eq:reasoning_selection}
\end{equation}
where the tuple is ordered lexicographically.
Thus, action prediction takes priority over reasoning reduction: a shorter
trace is preferred only when it achieves the same minimum action error.
The selected trace
$y_t^* = y_t^{m_t^*}$
provides state-specific supervision for what the policy should reason about at
control step $t$.

Applying this procedure to the offline demonstration dataset produces $\mathcal{D}_{\mathrm{sel}}
    =
    \left\{
    \left(x_t, a_t^*, y_t^{\mathrm{full}}, y_t^*\right)
    \right\},
$
which pairs each full reasoning trace with an action-grounded, state-dependent
reasoning target.
Because this selection is performed independently at every control state, the
same reasoning primitive may be retained for one action and omitted for the
next.

\subsection{Consistency Distillation}

The selected traces provide supervision for \emph{what} the policy should
reason about in each state, but learning these traces with supervised
fine-tuning alone does not guarantee that the resulting shorter reasoning
preserves the action behavior of the full-reasoning policy. In language models in particular, fine-tuning directly on shortened or removed reasoning degrades
accuracy~\cite{kang2025c3ot,deng2024explicit}.
We use consistency distillation to teach the policy state-dependent
reasoning while anchoring its actions to those produced with the full trace.

We initialize both a frozen teacher $T$ and a trainable student $S_\theta$
from the same full-reasoning policy $\pi_0$.
For each tuple
$(x_t,a_t^*,y_t^{\mathrm{full}},y_t^*) \in \mathcal{D}_{\mathrm{sel}}$,
the teacher is conditioned on the full reasoning trace
$y_t^{\mathrm{full}}$, while the student is trained on the selected trace
$y_t^*$.
The student is optimized with
\begin{equation}
\begin{aligned}
\mathcal{L}_{\mathrm{CD}}
={}&
\mathcal{L}_{\mathrm{reason}}(y_t^*)
+
\lambda_{\mathrm{act}}
\mathcal{L}_{\mathrm{act}}(a_t^*) \\
&+
\lambda_{\mathrm{KL}}
\mathcal{L}_{\mathrm{KL}}
\!\left(
T(\,\cdot\mid x_t,y_t^{\mathrm{full}})
\,\Vert\,
S_\theta(\,\cdot\mid x_t,y_t^*)
\right) \\
&+
\lambda_{\mathrm{hid}}
\mathcal{L}_{\mathrm{hid}}
\!\left(
T(x_t,y_t^{\mathrm{full}}),
S_\theta(x_t,y_t^*)
\right).
\end{aligned}
\label{eq:consistency_distillation}
\end{equation}
Here, $\mathcal{L}_{\mathrm{reason}}$ supervises the selected reasoning trace
and $\mathcal{L}_{\mathrm{act}}$ retains supervision from the demonstrated
action.
The KL term matches the student's action-token distribution to that of the
full-reasoning teacher, while $\mathcal{L}_{\mathrm{hid}}$ aligns their
action-token hidden representations.
Together, these objectives encourage the student to change \emph{how it
reasons} while preserving \emph{how it acts}.

This procedure can be viewed as self-distillation: both teacher and student start
from the same reasoning-capable VLA, but the teacher acts after the complete
reasoning trace whereas the student learns to reach the same action behavior
using state-dependent reasoning.
After training, the teacher is discarded.
At inference time, \methodname{} generates its selected reasoning and action
autoregressively in a single policy call, without candidate evaluation or an
external routing model.

\subsection{Implementation Details}
To preserve the autoregressive reasoning schema, omitted reasoning primitives
retain their primitive boundaries while their content is replaced by a single
atomic $\langle\mathrm{skip}\rangle$ token. This preserves the structured layout of 
tags and the overall layout while allowing the policy to explicitly learn
whether to generate each primitive. For consistency
distillation, the KL objective is applied at the action-token positions and
the representation loss matches final-layer action-token hidden states.
We use $\lambda_{\mathrm{act}}=1$,
$\lambda_{\mathrm{KL}}=1$, and
$\lambda_{\mathrm{hid}}=1$ in all experiments. We use the autoregressive VLA architectures and training hyperparameters of
the corresponding Full-Reasoning baselines~\cite{zawalski2024ecot,sridhar2026barx,belkhale2024minivla}
unless stated otherwise.

\section{Experimental Results}
\label{subsec:experiments}
Our experiments provide an empirical analysis of \methodname{}, evaluating adaptive embodied reasoning along several axes:
\begin{enumerate}
    \item Can \methodname{} reason less and reduce inference latency without sacrificing performance?
    \item Does reasoning adapt to the current control state?
    \item Does reasoning content causally affect control?
    \item How does adaptive reasoning compare with a fixed subset selected to minimize action-prediction error?
    \item Do these benefits extend to real-world manipulation?
\end{enumerate}

\textit{a) Evaluation setups:}
We evaluate \methodname{} across two simulated manipulation benchmarks and
a real-world robot setting, spanning different robot embodiments, reasoning
schemas, and VLA policies. The reasoning trace formats of each setting are
detailed in Appendix~\ref{subsec:reasoning-formats}.

\textbf{LIBERO-90.}
We evaluate MiniVLA~\cite{belkhale2024minivla} on LIBERO-90~\cite{liu2023libero}, which simulates 90 language-conditioned
manipulation tasks with a Franka Panda robot.
The reasoning annotations follow the ECoT-Lite~\cite{chen2025ecotlite}
format with seven reasoning primitives.
In addition to the standard task distribution, we evaluate robustness using LIBERO-PRO~\cite{zhou2025libero}, which introduces object, environment and object-position
perturbations while preserving the underlying task semantics.

\textbf{RoboCasa.}
We additionally evaluate MiniVLA on two RoboCasa~\cite{nasiriany2024robocasa} pick-and-place tasks using
a Kinova Jaco robot. We use the RoboCasa Jaco demonstrations, MimicGen-generated
trajectories, and reasoning annotations released with BAR-X~\cite{sridhar2026barx}.
The reasoning traces contain three primitives describing object grounding, next motion, and gripper path.
For out-of-distribution evaluation, we expand the target-placement region while keeping the task, robot and remaining environment conditions fixed.

\textbf{Real-World Manipulation.}
Finally, we evaluate adaptive reasoning during physical robot control using
OpenVLA~\cite{kim2024openvla} on a WidowX robot.
We use the seven-primitive reasoning format introduced by
ECoT~\cite{zawalski2024ecot} and evaluate on four pick-and-place tasks.
This setting tests whether a policy trained offline can adapt its reasoning during real-world execution while retaining the task performance of the full-reasoning policy.

\textit{b) Comparisons:}
We compare \methodname{} with standard VLA policies that predict
actions directly from observations and instructions
(\textbf{No Reasoning})~\cite{kim2024openvla, belkhale2024minivla}, and embodied chain-of-thought policies that generate a complete reasoning trace before each action
(\textbf{Full-Reasoning})~\cite{zawalski2024ecot}.
These comparisons evaluate whether adaptive reasoning retains the
performance benefits of full reasoning while reducing its inference
cost. Within each setting, \methodname{} uses the same architecture as the full-reasoning policy and is initialized from its checkpoint.
We additionally compare against a fixed reasoning subset to evaluate the benefit of state-dependent selection.

\textit{c) Metrics and training protocol:}
We report task success, the fraction of reasoning primitives
omitted, the number of generated reasoning tokens and
reasoning-decoding latency per policy model call.
To characterize adaptivity, we measure the retention rate of
each reasoning primitive across manipulation phases.
We initialize \methodname{} from the corresponding full-reasoning
checkpoint and apply our offline post-training procedure.
For schemas with seven primitives, we randomly sample 30
candidate masks and additionally include the masks corresponding
to empty and full reasoning traces.
For RoboCasa ($K=3$), we enumerate all eight possible masks.

\subsection{Adaptive Reasoning Performance and Efficiency}

\begin{figure}[t]
    \centering
    \includegraphics[width=\linewidth]{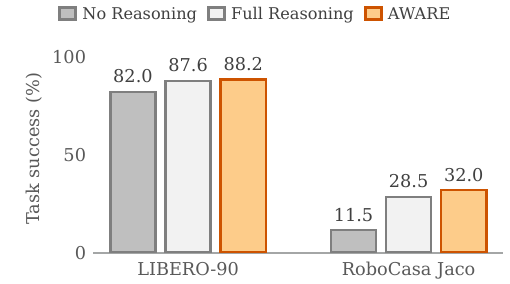}
    \caption{\textbf{Adaptive reasoning preserves the benefits of Full-Reasoning.}
On in-distribution evaluations, \methodname{} remains close to Full-Reasoning on both LIBERO-90 and RoboCasa, while retaining the large performance gain from explicit reasoning on RoboCasa (32.0\% vs.\ 11.5\% without reasoning).}
    \label{fig:rd-success}
\end{figure}

We first evaluate whether \methodname{} can reduce reasoning while preserving the control performance of the full-reasoning policy. As shown in Fig.~\ref{fig:rd-success}, \methodname{} matches the Full-Reasoning on LIBERO-90 (88.2\% vs.\ 87.6\%) and achieves comparable success to Full-Reasoning on RoboCasa (32.0\% vs.\ 28.5\%). On RoboCasa, the No Reasoning baseline achieves only 11.5\%, highlighting the benefit of explicit reasoning and showing that \methodname{} retains this benefit despite generating shorter traces.

\begin{figure}[b]
    \centering
    \includegraphics[width=\linewidth]{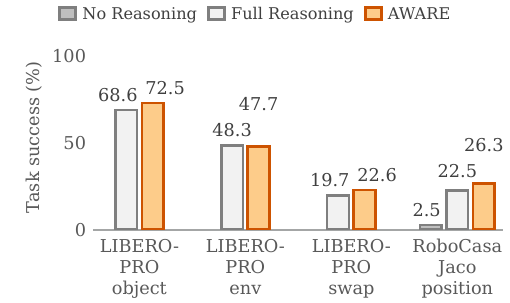}
    \caption{\textbf{Adaptive reasoning remains competitive under distribution shift.}
    On LIBERO-PRO, \methodname{} matches Full-Reasoning across object,
    environment, and position perturbations, and also improves performance on the
    RoboCasa target-position shift.}
    \label{fig:rd-ood}
\end{figure}

These benefits persist under distribution shift
(Fig.~\ref{fig:rd-ood}).
On the LIBERO-PRO object, environment, and position-swap perturbations, \methodname{} achieves 72.5\%, 47.7\%, and 22.6\% success, compared with 68.6\%, 48.3\%, and 19.7\% for Full-Reasoning.
On the RoboCasa target-position shift, \methodname{} reaches 26.3\% success, compared with 22.5\% for Full-Reasoning and only 2.5\% without reasoning. These results suggest that adaptive reasoning preserves the robustness of the full-reasoning policy across the tested distribution shifts.

Crucially, this performance is achieved with less reasoning and lower decoding latency. On LIBERO-90 and RoboCasa, \methodname{} omits 11.7\% and 29.8\% of reasoning primitives, respectively.
The average reasoning length decreases from 229.0 to 192.0 tokens
per model call on LIBERO-90 (16.2\%) and from 108.0 to 76.3 on
RoboCasa (29.4\%). These shorter traces reduce reasoning-decoding latency by 87\,ms and 73\,ms per model call, respectively.
The VLA makes these reasoning decisions directly, without an
external router or an online search over candidate traces.

\subsection{State-Dependent Reasoning}
 \label{sec:rd-state-dependent}

We next ask whether \methodname{} simply generates less reasoning on average or adapts its reasoning to the current control state. To study this, we group policy calls by manipulation phase and measure the retention rate of each reasoning primitive.

For LIBERO and RoboCasa, we automatically assign phase labels using simulator-detected grasp contact, the object’s height relative to its initial height, its horizontal distance to the target and its grasp or lift history. These labels are independent of the generated reasoning. In LIBERO, model calls before the first grasped lift of more than
2.5\,cm are labeled \textit{approach} or \textit{grasp} according
to whether grasp contact is absent or present.
After this lift, model calls with a maintained grasp are labeled
\textit{alignment} when the object is within
8\,cm of the goal in the horizontal plane, and \textit{transport}
otherwise. Loss of grasp within the goal region is labeled
\textit{release}.
We measure skipping separately for each reasoning primitive:
seven in LIBERO and three in RoboCasa
(Sec.~\ref{subsec:experiments}).
A primitive is skipped when its content is replaced by the skip
token. Each phase contrast reports the difference in skip
rates, in percentage points, between the first and second named
phases. Positive values therefore indicate more skipping in the
first phase.
 
 \begin{table}[t]
 \centering
 \small
 \setlength{\tabcolsep}{5pt}
 \renewcommand{\arraystretch}{1.15}
 \begin{tabular}{@{}lrrr@{}}
 \toprule
 Phase contrast & $\Delta_{\mathrm{skip}}$ (pp) & 95\% CI & Holm $p$ \\
 \midrule
 \multicolumn{4}{@{}l}{\textbf{LIBERO -- Mean over 7 primitives}} \\[1pt]
 Align $-$ Approach & $+33.7$ & $[23.9, 43.3]$ & $0.0006$ \\
 Align $-$ Grasp & $+47.5$ & $[36.9, 58.5]$ & $0.0006$ \\
 Align $-$ Transport & $+32.4$ & $[22.1, 42.9]$ & $0.0006$ \\
 \addlinespace[3pt]
 \multicolumn{4}{@{}l}{\textbf{LIBERO -- MOVE}} \\[1pt]
 Release $-$ Transport & $+67.9$ & $[35.7, 96.4]$ & $0.0265$ \\
 \addlinespace[3pt]
 \multicolumn{4}{@{}l}{\textbf{RoboCasa -- Next motion}} \\[1pt]
 Release $-$ Transport & $+49.1$ & $[27.5, 68.1]$ & $0.0322$ \\
 \addlinespace[3pt]
 \multicolumn{4}{@{}l}{\textbf{RoboCasa -- Object boxes}} \\[1pt]
 Transport $-$ Grasp & $-28.8$ & $[-44.9, -11.8]$ & $0.0382$ \\
 \bottomrule
 \end{tabular}
 \caption{\textbf{Phase-dependent skipping of reasoning primitives.}
 Selected significant phase contrasts are shown. Positive values mean
 more skipping in the left-hand phase. The LIBERO aggregate averages
 over seven reasoning primitives. Intervals are pointwise 95\%
 confidence intervals; $p$-values are Holm-corrected across all 120
 tested contrasts.}
 \label{tab:rd-phase-changes}
 \end{table}

\begin{figure}[b]
    \centering
    \includegraphics[trim={0.5cm 0cm 0cm 0cm}, width=\textwidth]{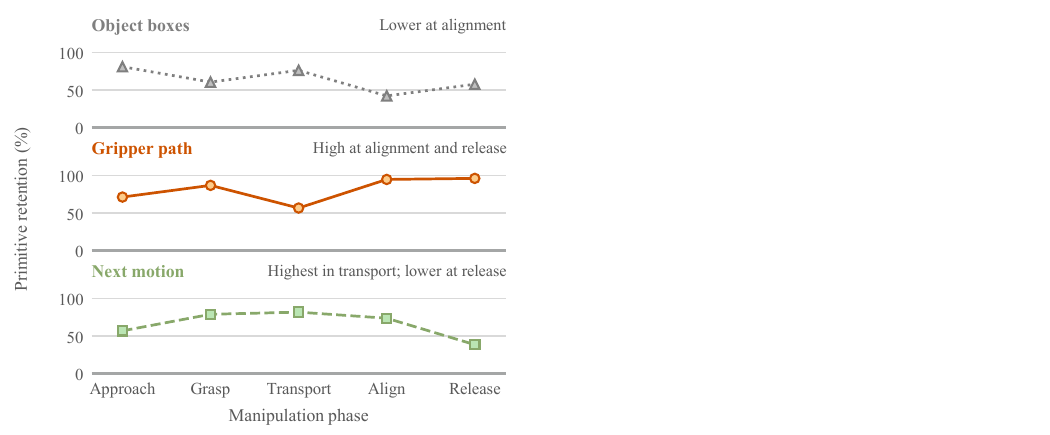}
  \caption{\textbf{AWARE adapts what it reasons about across manipulation phases.}
Average primitive-retention rates over 200 RoboCasa evaluation episodes across two tasks show distinct state-dependent reasoning patterns. Next-motion retention peaks during transport, while gripper-path reasoning is retained most often during alignment and release.}
    \label{fig:rd-retention}
\end{figure}
Table~\ref{tab:rd-phase-changes} shows significant phase-dependent changes in reasoning selection.
On LIBERO-90, the mean skip rate across primitives is
47.5 percentage points higher during alignment than grasp,
with similarly large differences relative to approach and
transport. The \texttt{MOVE} primitive is skipped 67.9 percentage
points more often during release than during transport.
On RoboCasa, next-motion reasoning shows a similar pattern,
with a 49.1-percentage-point increase in skipping from transport
to release. Object-box reasoning, however, is retained more
often during transport than during grasp.
Figure~\ref{fig:rd-retention} further illustrates the distinct
retention patterns of individual primitives on RoboCasa.
Next-motion retention peaks during transport and decreases
during release, whereas gripper-path retention is higher during
grasp, alignment and release than during transport.
Object-box retention also decreases from transport to alignment.

These results show that \methodname{} does more than learn a fixed compression of the full reasoning trace. Both the amount and content of its reasoning vary during execution:
different reasoning primitives become relevant at different stages of manipulation, and the same primitive can be retained for one action and omitted for another.

\subsection{Causal Effects of Reasoning}
We test whether the reasoning retained by \methodname{} causally
affects control, rather than merely correlating with the current
manipulation state. We compare native policy execution with five interventions. First, we re-decode the action from the unchanged reasoning trace to check whether the intervention procedure itself affects behavior. We then corrupt either a frequently or rarely selected reasoning primitive by reversing directional terms, such as left and right,
or mirroring spatial coordinates, while leaving the remaining
reasoning unchanged. Finally, we replace the complete trace with reasoning generated by the same model in another episode of the same task, drawn from either the same or a different manipulation phase. To isolate reasoning content from trace length, we pad or truncate each intervened trace to match the number of reasoning tokens in the original policy call.

\begin{figure}[t]
 \centering
 \includegraphics[width=\linewidth]{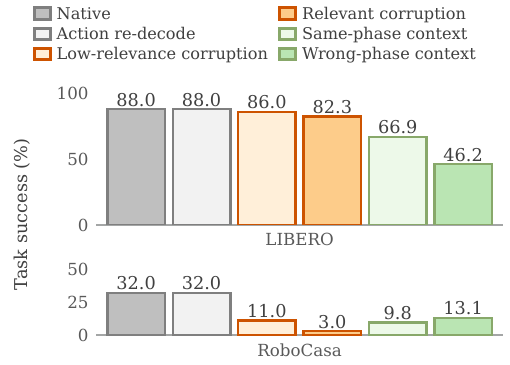}
 \caption{\textbf{Action-relevant reasoning causally affects control.}
At a matched reasoning budget, corrupting action-relevant reasoning causes a larger drop in task success than corrupting low-relevance reasoning, while re-decoding unchanged reasoning leaves performance unchanged. Replacing the native trace with reasoning from another control state further degrades performance on both benchmarks.}
 \label{fig:rd-causality}
 \end{figure}
 
As shown in Fig.~\ref{fig:rd-causality}, re-decoding actions from
unchanged reasoning matches native execution, with 88.0\% success
on LIBERO-90 and 32.0\% on RoboCasa.
On LIBERO-90, corrupting a rarely selected primitive reduces
success to 86.0\%, whereas corrupting a frequently selected
primitive reduces it to 82.3\%. On RoboCasa, both interventions substantially reduce success from the 32.0\% baseline, to 11.0\% and 3.0\%, respectively. The larger performance drops when frequently selected primitives are corrupted suggest that the learned selection favors reasoning that the policy uses for control.

Replacing native reasoning with a trace from another control
state reduces task success by up to 41.8 percentage points on
LIBERO-90 and 22.2 percentage points on RoboCasa.
On LIBERO-90, different-phase replacements cause a larger
drop than same-phase replacements, whereas both replacement
conditions substantially degrade performance on RoboCasa.
Together, these interventions show that reasoning content
causally affects control at a matched token budget and that
reasoning generated for another state is not generally
interchangeable with the policy's current trace.
 \begin{figure}[t]
    \centering
    \includegraphics[width=\linewidth]{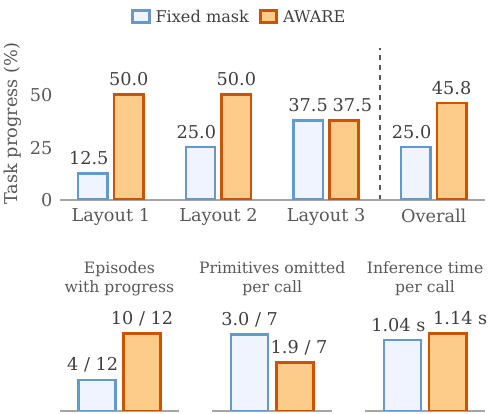}
\caption{\textbf{Adaptive reasoning improves task progress under an unseen instruction.}
Compared with a fixed mask selected by optimizing action-prediction error, \methodname{} retains more reasoning and achieves higher progress, with slightly higher inference latency.
Results span three object layouts with four episodes per layout
and policy.   \label{fig:fixed-mask}}
\end{figure}

\begin{figure*}[t]
\centering
\includegraphics[trim={0cm 9cm 0cm 0.7cm},clip, width=\textwidth]{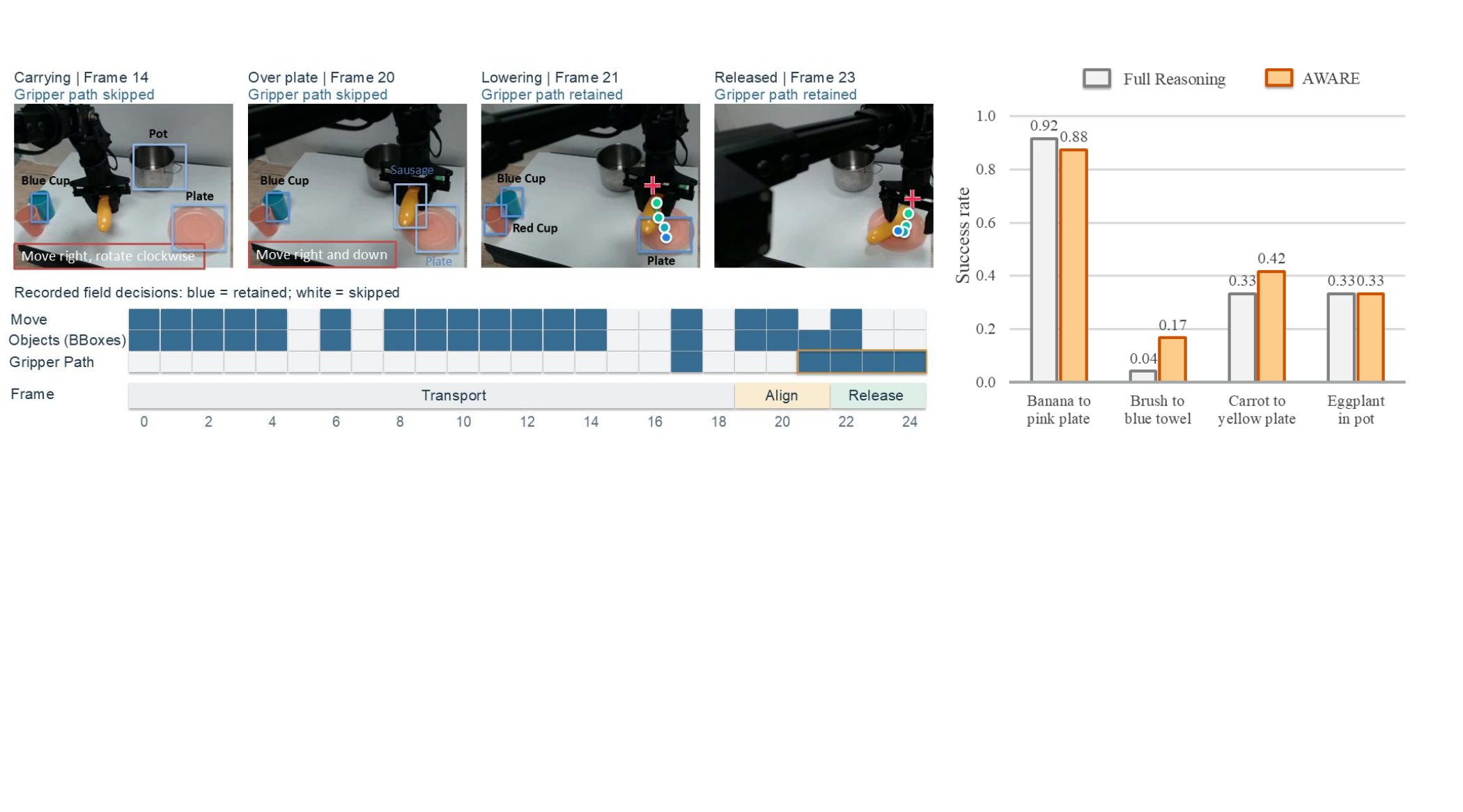}
\caption{\textbf{AWARE transfers adaptive reasoning to real-world manipulation.}
\textbf{Left:} In a representative OpenVLA-ECoT rollout on WidowX, reasoning changes with the manipulation phase: gripper-path reasoning is omitted during transport and retained near alignment and release. The heatmap shows three representative primitives over 25 policy calls.
\textbf{Right:} Across four real-world tasks, AWARE achieves task success comparable to Full-Reasoning while reasoning selectively.}
\label{fig:real_world}
\end{figure*}

\subsection{Adaptive versus Fixed Reasoning Masks}
\label{subsec:fixed-mask}
We next ask whether adaptive reasoning improves task performance
over a fixed reasoning subset under distribution shift.
We distill a \emph{fixed-mask} variant of OpenVLA-ECoT that
always omits the same three of the seven reasoning primitives. This matches the
average reasoning reduction of \methodname{} on the in-distribution WidowX
tasks, where it omits 2.9 of 7 primitives, and enables a controlled comparison
at an equal reasoning budget. Among the masks that omit three primitives, we
select the one with the lowest mean action-prediction error, using the same
action-grounded criterion as \methodname{}.
We evaluate both policies on a WidowX task
(setup in Sec.~\ref{subsec:real-world}) with the out-of-distribution
instruction \emph{put the banana on the plate of the same color}.
This instruction requires identifying the target plate by its
color match to the banana
(details in Appendix~\ref{sec:fixedmask}).
As shown in Fig.~\ref{fig:fixed-mask}, \methodname{} grasps the
banana in 10 of 12 episodes, compared with 4 of 12 for the
fixed-mask policy, and achieves 45.8\% task progress versus 25.0\%. On average, \methodname{} omits 1.9 of 7 primitives compared
with 3.0 for the fixed-mask policy, with per-call inference
times of 1.14\,s and 1.04\,s, respectively.

These results suggest that even a fixed subset optimized for
action prediction can limit task performance under distribution shift. In this unfamiliar setting, \methodname{} retains more reasoning and achieves higher task progress, at a modest increase in inference latency.

\subsection{Adaptive Reasoning Efficiency}

Average efficiency gains do not fully capture how \methodname{}
allocates reasoning across deployment trajectories.
Table~\ref{tab:reasoning-efficiency} reports dataset-wide averages alongside the 5th and 95th percentiles of per-episode mean metrics.
At the 95th percentile, episode-mean primitive skip rates reach
21.8\% on LIBERO-90, 54.1\% on RoboCasa, and 71.1\% on WidowX.
These distributions show that the policy uses substantially
different reasoning budgets across episodes.

This variation also translates into differences in decoding
latency. On WidowX, the 5th percentile of episode-mean reasoning-decoding latency is 811\,ms, 39.6\% below the dataset-wide Full Reasoning mean. Together with the phase-dependent retention patterns, these results show that \methodname{} varies both which primitives it retains during execution and how much reasoning it generates across episodes. Across the evaluated settings, these reductions in reasoning cost are accompanied by task performance comparable to Full Reasoning.

\begin{table}[h]
\centering
\footnotesize
\setlength{\tabcolsep}{3.5pt}
\renewcommand{\arraystretch}{1.18}

\begin{tabular}{@{}lrrr@{}}
\toprule
Metric (unit) & Full $\to$ \methodname{} & $\Delta$ (\%) & P5--P95 \\
\midrule
\multicolumn{4}{@{}l}{\textbf{LIBERO-90}~\textemdash~900 ep., MiniVLA 0.5B, GH200}\\[1pt]
\nc~Primitive skip (\%)
  & $11.65$ & --- & 2.4--21.8 \\
\dn~Reasoning bodies (tok.)
  & $229 \to 192.0$ & \dn{16.2} & 140.9--260.2 \\
\dn~Total output (tok.)
  & $248 \to 213.9$ & \dn{13.7} & 180.8--300.1 \\
\dn~Decode reasoning (ms)
  & $537 \to 450$ & \dn{16.2} & 330--520 \\
\midrule
\multicolumn{4}{@{}l}{\textbf{WidowX}~\textemdash~96 ep., OpenVLA-ECoT 7B, H200 TensorRT-LLM}\\[1pt]
\nc~Primitive skip (\%)
  & $40.85$ & --- & 16.3--71.1 \\
\dn~Reasoning bodies (tok.)
  & $187 \to 135.3$ & \dn{27.65} & 71.8--188.0 \\
\dn~Total output (tok.)
  & $281 \to 229.1$ & \dn{18.5} & 159.3--321.6 \\
\dn~Decode reasoning (ms)
  & $1{,}343.5 \to 1{,}104.1$ & \dn{17.8} & 811--1{,}315 \\
\midrule
\multicolumn{4}{@{}l}{\textbf{RoboCasa}~\textemdash~200 ep., MiniVLA 0.5B, GH200 }\\[1pt]
\nc~Primitive skip (\%)
  & $29.82$ & --- & 13.8--54.1 \\
\dn~Reasoning bodies (tok.)
  & $108 \to 76.3$ & \dn{29.4} & 46.9--98.3 \\
\dn~Decode reasoning (ms)
  & $252 \to 179$ & \dn{29.0} & 110--230 \\
\bottomrule
\end{tabular}
\caption{\textbf{\methodname{} reduces reasoning and decoding cost across models and embodiments.}
We report dataset-wide means and relative reductions from Full Reasoning.
P5--P95 denotes the 5th--95th percentile range of \methodname{}'s
per-episode means.
\dn~indicates a reduction; \nc~indicates the primitive skip rate.}\label{tab:reasoning-efficiency}
\end{table}

\subsection{Real-World Robot Manipulation}
\label{subsec:real-world}
Finally, we evaluate \methodname{} on a WidowX robot by
post-training OpenVLA-ECoT~\cite{zawalski2024ecot} with adaptive reasoning.
We evaluate four pick-and-place tasks in two environments:
banana-to-pink-plate and brush-to-blue-towel on a tabletop,
and carrot-to-yellow-plate and eggplant-in-pot in a toy sink.
For each policy, we run eight rollouts for each of three object
layouts per task, yielding 24 episodes per task and 96 episodes
per policy, or 192 episodes in total.
As shown in Fig.~\ref{fig:real_world}, \methodname{} achieves
task success comparable to the full-reasoning OpenVLA-ECoT
baseline while generating less reasoning.
During deployment, it omits 40.85\% of reasoning primitives
on average, reducing total output tokens by 18.5\% and
reasoning-decoding latency by 239\,ms per policy call.
In the separate unseen-instruction evaluation
(Sec.~\ref{subsec:fixed-mask}), \methodname{} omits 27\% of
primitives, retaining more reasoning in this unfamiliar setting.
We also observe similar phase-dependent reasoning patterns
in simulation and on the physical robot.
On RoboCasa, next-motion and object-box retention are high
during transport and decrease near the destination, where
gripper-path reasoning becomes the most frequently retained
primitive (Fig.~\ref{fig:rd-retention}).
A similar shift appears in the WidowX rollout visualizations
(Fig.~\ref{fig:real_world}), despite the different policy
backbones: MiniVLA for RoboCasa and OpenVLA-ECoT for WidowX.
We hypothesize that motion and target-grounding reasoning
are particularly useful during transport, while gripper-path
reasoning becomes more useful for precise placement near
the goal.

\section{CONCLUSION}

We introduced \methodname{}, an offline approach that teaches reasoning-capable VLAs to adapt what and how much they reason about at each control step. Using action prediction as a task-grounded signal, \methodname{} identifies state-dependent reasoning targets and distills them back into the same policy while preserving full-reasoning action behavior. Across simulated and real-world manipulation, \methodname{} reduces explicit reasoning and inference cost while maintaining the benefits of full reasoning.
We further find that reasoning changes systematically throughout execution, and controlled interventions show that action-relevant reasoning causally affects control at a matched token budget.
Under an unseen real-world instruction, \methodname{} increases its reasoning and achieves higher task progress than a fixed reasoning mask optimized for action prediction.
Together, our results suggest that effective embodied reasoning is not simply a question of reasoning more or less, but of performing the right reasoning for the current action.

While our experimental results are promising, our approach has several limitations.
First, our reasoning selection criterion measures the utility of reasoning through its effect on the current action and may therefore overlook reasoning that is only useful over longer horizons.
Second, while \methodname{} can identify which annotated reasoning primitives are useful for control, it does not determine what reasoning primitives should be defined for a new robot or task.
Finally, our objective does not directly optimize reasoning-decoding latency. Future work could optimize reasoning decisions for long-horizon task returns, for example through reinforcement learning, while explicitly balancing control performance and inference cost.

\bibliographystyle{IEEEtran}
\bibliography{references}

\clearpage
\twocolumn[{%
\begin{center}
\begin{minipage}{\textwidth}
\centering
\settablecaptype
\caption{\textbf{Training overview.} Global batch is
(per-device batch)$\times$(gradient accumulation)$\times$(number of GPUs).
Updates are optimizer steps. MiniVLA is used on LIBERO-90 and RoboCasa, and
OpenVLA-ECoT on the real WidowX robot.}
\label{tab:overview}
\footnotesize
\setlength{\tabcolsep}{4pt}
\begin{tabular}{llllll}
\toprule
 & \multicolumn{2}{c}{\textbf{LIBERO-90}} & \multicolumn{2}{c}{\textbf{RoboCasa}} & \textbf{WidowX} \\
\cmidrule(lr){2-3}\cmidrule(lr){4-5}\cmidrule(lr){6-6}
 & Full-Reasoning & \methodname{} (CD) & Full-Reasoning & \methodname{} (CD) & \methodname{} (CD) \\
\midrule
Backbone & \multicolumn{2}{l}{Qwen2.5-0.5B, DINOv2+SigLIP} & \multicolumn{2}{l}{Qwen2.5-0.5B, DINOv2+SigLIP} & Llama-2 7B, DINOv2+SigLIP \\
Initialization & base VLM & full reasoning, 100k & base VLM & full reasoning, 30k & released ECoT-Bridge \\
Updates & 100{,}000 & 10{,}000 & 30{,}000 & 2{,}000 & {10{,}500} \\
Global batch & 128 & 128 & 256 & 32 & 128 \\
Learning rate & $2{\times}10^{-5}$ & $10^{-5}$ peak & $2{\times}10^{-5}$ & $2{\times}10^{-5}$ & {$10^{-5}$ peak} \\
Schedule & warmup, constant, cosine & warmup, cosine & constant & constant & warmup, cosine \\
Trainable & full model & full model & full model & full model & full model \\
\bottomrule
\end{tabular}
\end{minipage}
\end{center}
\vspace{8pt}}]

\appendix[Training Details]
\setcounter{topnumber}{2}\setcounter{bottomnumber}{2}\setcounter{totalnumber}{2}

This appendix lists the training settings needed to reproduce the policies
in the main paper. \methodname{} is trained in two stages. First, a
full-reasoning policy (the teacher) is obtained. On LIBERO-90 and RoboCasa,
it is trained with supervised fine-tuning (SFT); on WidowX, the released
OpenVLA-ECoT Bridge checkpoint~\cite{zawalski2024ecot}\footnote{\url{https://huggingface.co/Embodied-CoT/ecot-openvla-7b-bridge}}
serves as the teacher. Second, the teacher is post-trained into the
adaptive student by self-distillation (consistency distillation, CD) on
action-predictive reasoning targets. The No Reasoning baselines are
trained following the ECoT recipe~\cite{zawalski2024ecot} for action-only policies. Table~\ref{tab:overview}
summarizes the settings, and the subsections below give the details for each benchmark.
Most policies are trained on NVIDIA GH200 GPUs; the LIBERO-90 action-only policy
uses one NVIDIA H100 GPU and the fixed-mask policy AMD MI325X GPUs.

\subsection{Common settings}
\label{subsec:reasoning-formats}
\textbf{Reasoning trace formats.}
For LIBERO-90 and WidowX, we use the seven-field reasoning schema from
ECoT~\cite{zawalski2024ecot}: PLAN, VISIBLE OBJECTS, SUBTASK REASONING,
SUBTASK, MOVE REASONING, MOVE, and GRIPPER POSITION. Following the Bridge V2 ECoT~\cite{zawalski2024ecot} annotations released for WidowX, GRIPPER POSITION is replaced by GRIPPER PATH, which denotes future gripper positions.
The final ACTION output is emitted after the reasoning trace and is not counted as a reasoning primitive. For RoboCasa, we use the BAR-X~\cite{sridhar2026barx} representation with three primitives: object bounding boxes, future gripper path, and next motion.
Following ECoT~\cite{zawalski2024ecot}, primitives are generated
autoregressively in a single sequence before the action.

\textbf{Skip token.}
A skipped primitive keeps its tag, and its content is replaced by one
atomic $\langle\mathrm{skip}\rangle$ token, so all later tokens keep their
position in the schema. For the MiniVLA policies (LIBERO-90 and RoboCasa), this
is the reserved \texttt{<|fim\_pad|>} token of the Qwen2.5 tokenizer. The
Llama-2 tokenizer of OpenVLA-ECoT has no such token, so on WidowX we add
\texttt{<|fim\_pad|>} to its vocabulary as a new token.

\textbf{Targets.}
For every training frame, the frozen teacher scores each candidate reasoning
variant by its action error $e_t(m)$ of Eq.~\eqref{eq:action_error}, the L1
distance between the decoded and the demonstrated action. In all three
settings, the target is selected with Eq.~\eqref{eq:reasoning_selection}: the
variant with the lowest action error, with exact ties broken in favor of the
shorter trace.

\subsection{LIBERO-90 (MiniVLA)}
\label{sec:libero}

\subsubsection{Full-reasoning and action-only policies}

Before the \methodname{} post-training round, we reproduce the ECoT-Lite~\cite{chen2025ecotlite} setting for MiniVLA on LIBERO-90, which yields the full-reasoning and action-only policies below. Both policies are fine-tuned from the same pretrained MiniVLA base
(Qwen2.5-0.5B with fused DINOv2 and SigLIP encoders) on the LIBERO-90
demonstrations. Actions are discretized by a VQ tokenizer pretrained on
LIBERO-90 (7 codes per chunk, 128-dimensional embeddings, 512 latent
dimensions), and each model call predicts an 8-step action chunk that is executed
in full. Proprioception is not used, and the vision encoders are trained
together with the language model. Image augmentations follow the ECoT
training recipe~\cite{zawalski2024ecot}.

\begin{table}[!tb]
\centering
\caption{\textbf{LIBERO-90 SFT.} The action-only policy omits the reasoning
from the target and is otherwise identical in schedule and global batch.}
\label{tab:libero-sft}
\footnotesize
\begin{tabularx}{\columnwidth}{@{}>{\raggedright\arraybackslash}p{0.36\columnwidth}>{\raggedright\arraybackslash}X@{}}
\toprule
Parameter & Value \\
\midrule
Updates & 100{,}000 \\
Global batch & 128 (16 $\times$ 2 accum.\ $\times$ 4 GPUs) \\
Learning rate & \nt{$2{\times}10^{-5}$}, 700 warmup steps, constant, then cosine cooldown to $10^{-6}$ \\
Optimizer & AdamW, $\beta_2{=}0.95$, weight decay 0 \\
Image augmentation & ECoT recipe~\cite{zawalski2024ecot} \\
Shuffle buffer & 256{,}000 \\
\bottomrule
\end{tabularx}
\end{table}

The learning rate is held constant and then annealed with a cosine schedule at the end of training.

\subsubsection{Consistency distillation}

The adaptive policy is distilled from the full-reasoning checkpoint
after 100{,}000 updates, which serves as both the initialization and the frozen
teacher; Table~\ref{tab:libero-cd} lists the settings.

\begin{table}[!tb]
\centering
\caption{\textbf{LIBERO-90 consistency distillation.}}
\label{tab:libero-cd}
\footnotesize
\begin{tabularx}{\columnwidth}{@{}>{\raggedright\arraybackslash}p{0.36\columnwidth}>{\raggedright\arraybackslash}X@{}}
\toprule
Parameter & Value \\
\midrule
Init.\ and teacher & full-reasoning 100k checkpoint \\
Targets & 476{,}773 frames \\
Updates & 10{,}000 \\
Global batch & 128 (4 $\times$ 4 accum.\ $\times$ 8 GPUs) \\
Learning rate & $3.5{\times}10^{-6}\!\rightarrow\!10^{-5}$ over 500 steps \\
 & then cosine decay \\
Loss weights $\lambda$ & action, KL, hidden: all 1 \\
KL temperature & 1 \\
Trainable & full model, vision encoders included \\
\bottomrule
\end{tabularx}
\end{table}

\begin{figure*}[t]
\centering
\includegraphics[width=\textwidth]{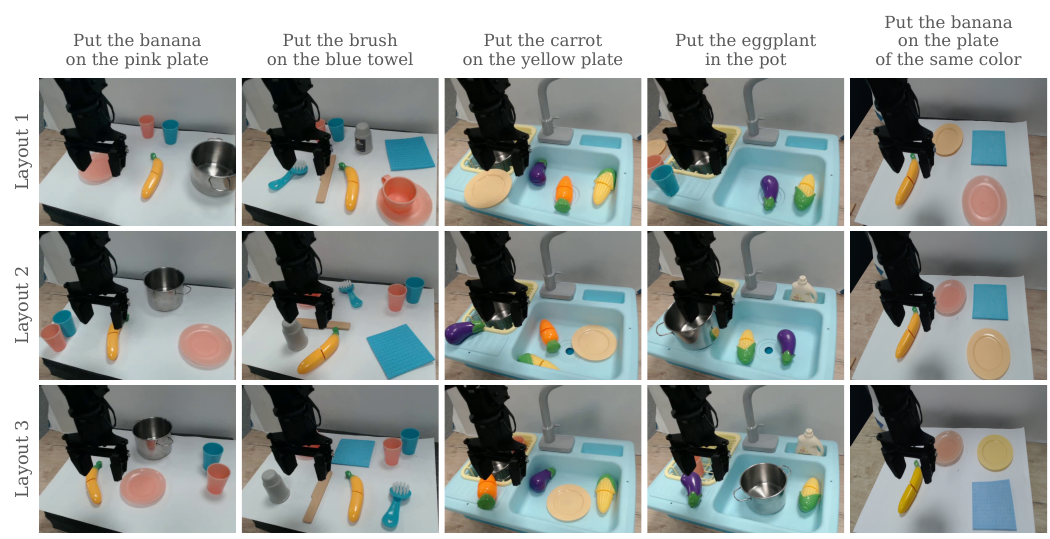}
\caption{\textbf{Real-robot scene setups.} Initial scene of each object layout
on the WidowX robot, one column per instruction. The first four columns are the
evaluation tasks of Sec.~\ref{subsec:real-world}; the last column is the unseen
instruction of Sec.~\ref{subsec:fixed-mask}.}
\label{fig:rw-setups}
\end{figure*}

\subsection{RoboCasa (MiniVLA, Kinova Jaco)}
\label{sec:robocasa}

\textbf{Data.}
We use the Jaco pick-and-place data released with BAR-X~\cite{sridhar2026barx}, including its reasoning annotations. The training set mixes 100 real demonstrations (34{,}386 frames) with 1{,}800
MimicGen trajectories (805{,}213 frames) of two pick-and-place tasks. The
nominal mixture weights are 1.0 and 0.05. After balancing the sources by size, the effective sampling split is about 46\% to 54\%. A wrist camera is not
used.

\begin{table}[!tb]
\centering
\caption{\textbf{RoboCasa training.}}
\label{tab:robocasa}
\footnotesize
\begin{tabularx}{\columnwidth}{@{}>{\raggedright\arraybackslash}p{0.36\columnwidth}>{\raggedright\arraybackslash}X@{}}
\toprule
Parameter & Value \\
\midrule
\multicolumn{2}{l}{\textit{Full-reasoning SFT (teacher)}} \\
Updates & 30{,}000 \\
Global batch & 256 (32 $\times$ 8 GPUs) \\
Learning rate & $2{\times}10^{-5}$, constant \\
Image augmentation & none \\
\midrule
\multicolumn{2}{l}{\textit{Consistency distillation (student)}} \\
Init.\ and teacher & SFT checkpoint at update 30{,}000 \\
Updates & 2{,}000 \\
Global batch & 32 (4 $\times$ 2 accum.\ $\times$ 4 GPUs) \\
Learning rate & $2{\times}10^{-5}$ \\
Weight decay, grad.\ clip & 0, 1.0 \\
Targets & 797{,}992 frames \\
Shuffle buffer & 256{,}000 \\
\bottomrule
\end{tabularx}
\end{table}

The distillation targets cover 95\% of the trajectories of each source, and
the remaining 5\% are held out. The reasoning loss also supervises the
terminator of every reasoning primitive, so that a skip token ends its primitive
instead of being followed by content.

\subsection{Real robot (OpenVLA-ECoT, WidowX)}
\label{sec:bridge}

We build on the released OpenVLA-ECoT Bridge checkpoint~\cite{zawalski2024ecot} (\texttt{Embodied-CoT/\allowbreak ecot-\allowbreak openvla-\allowbreak 7b-\allowbreak bridge} on Hugging Face), which serves as both the initialization and the frozen teacher, and we thank its authors for releasing it. The adaptive policy is distilled from this
checkpoint. The Bridge reasoning cache holds 104{,}752 frames, of which 82{,}294
carry reasoning and 22{,}458 are action-only. Action-only frames are
formatted with all primitives omitted. All parameters of the model are fine-tuned.

\textbf{Reasoning and action losses.} On WidowX, the skip token is new to the
Llama-2 vocabulary and is rarely generated under the plain reasoning
cross-entropy. $\mathcal{L}_{\mathrm{reason}}$ in
Eq.~\eqref{eq:consistency_distillation} therefore adds three terms on the skip
token: a cross-entropy at positions where the target skips a primitive, a
penalty on its probability at positions where the target keeps the primitive,
and a cross-entropy on the token that follows a skip. For \methodname{}, these
terms are active during the first 6{,}000 of the 10{,}500 updates.
$\mathcal{L}_{\mathrm{act}}$ also includes the end-of-sequence token.

\begin{table}[!tb]
\centering
\caption{\textbf{Bridge/WidowX consistency distillation.}}
\label{tab:bridge}
\footnotesize
\begin{tabularx}{\columnwidth}{@{}>{\raggedright\arraybackslash}p{0.36\columnwidth}>{\raggedright\arraybackslash}X@{}}
\toprule
Parameter & Value \\
\midrule
Init.\ and teacher & released ECoT-Bridge checkpoint \\
\nt{Targets} & \nt{per-state selection} \\
\nt{Updates} & \nt{10{,}500} \\
\nt{Global batch} & \nt{128} \\
\nt{Fine-tuning} & \nt{full model (no LoRA)} \\
\nt{Learning rate} & \nt{$1{\times}10^{-5}$} \\
Warmup, final lr & 500 steps, cosine to $10^{-6}$ \\
\nt{Optimizer} & \nt{AdamW, weight decay 0} \\
Gradient clipping & norm 1.0 \\
Loss weights $\lambda$ & action, KL, hidden: all 1 \\
Skip-token terms in $\mathcal{L}_{\mathrm{reason}}$ & 3 terms, weight 1 each for the first 6{,}000 updates, 0 afterwards \\
KL temperature & 1 \\
\bottomrule
\end{tabularx}
\end{table}

\subsection{Real-robot scene setups}
\label{sec:realworld-vis}
Fig.~\ref{fig:rw-setups} shows the three object layouts of each of the four
evaluation tasks of Sec.~\ref{subsec:real-world} and of the unseen instruction
of Sec.~\ref{subsec:fixed-mask}.

\subsection{Fixed-mask baseline (OpenVLA-ECoT, WidowX)}
\label{sec:fixedmask}

\textbf{Mask selection.} The fixed-mask policy of
Sec.~\ref{subsec:fixed-mask} uses one reasoning mask for every frame. We choose
it with the same action-grounded criterion that produces the per-state
\methodname{} targets. For each training frame, the frozen full-reasoning policy
scores the candidate masks by the action-prediction error of
Eq.~\eqref{eq:action_error}. Instead of selecting the best mask per frame
(Eq.~\eqref{eq:reasoning_selection}), we average the error of each mask over all
frames on which it was scored and rank the masks by this mean. To
obtain a fixed policy whose reasoning reduction is comparable to that of
\methodname{}, we select the lowest-error mask among those that omit three of the
seven primitives: SUBTASK REASONING, MOVE REASONING, and GRIPPER PATH. On the
scoring corpus it shortens the reasoning to 207 tokens per frame. 

\textbf{Training.} The fixed-mask policy starts from the same released
ECoT-Bridge checkpoint, which also serves as the frozen teacher, and is trained
on the same 104{,}752-frame cache with the same consistency-distillation losses
as \methodname{}. Every reasoning frame receives the fixed mask as its target;
action-only frames are formatted with all primitives omitted, as for
\methodname{}. Like
\methodname{}, it fine-tunes the full model for 10{,}500 updates with the same
optimizer and loss weights (Table~\ref{tab:fixedmask-train}).
The final checkpoint is deployed.

\begin{table}[!tb]
\centering
\caption{\textbf{Bridge/WidowX fixed-mask distillation.} Same parameters as
Table~\ref{tab:bridge}.}
\label{tab:fixedmask-train}
\footnotesize
\begin{tabularx}{\columnwidth}{@{}>{\raggedright\arraybackslash}p{0.36\columnwidth}>{\raggedright\arraybackslash}X@{}}
\toprule
Parameter & Value \\
\midrule
Init.\ and teacher & released ECoT-Bridge checkpoint \\
Targets & fixed mask: omit SUBTASK REASONING, MOVE REASONING, GRIPPER PATH \\
Updates & 10{,}500 \\
Global batch & 128 \\
Fine-tuning & full model (no LoRA) \\
Learning rate & $1{\times}10^{-5}$ \\
Warmup, final lr & 500 steps, cosine to $10^{-6}$ \\
Optimizer & AdamW, weight decay 0 \\
Gradient clipping & norm 1.0 \\
Loss weights $\lambda$ & action, KL, hidden: all 1 \\
Skip-token terms in $\mathcal{L}_{\mathrm{reason}}$ & 3 terms, weight 1 each, all updates \\
KL temperature & 1 \\
\bottomrule
\end{tabularx}
\end{table}

\textbf{Evaluation.} Both policies are compiled with TensorRT-LLM and run on the
same H200 inference setup. We evaluate them on the instruction ``put the banana
on the plate of the same color'' in the tabletop scene, which contains a yellow
plate, a pink plate, and a towel, so the target is identified only by its color.
We use three object layouts with four rollouts each (12 episodes per policy)
and score each episode as 0.5 if the robot grasps the banana and 1 if it also
places it on the plate of the same color; Fig.~\ref{fig:fixed-mask} reports the
mean score in percent. \methodname{} is ahead in two layouts and tied in the
third.

\end{document}